\documentclass[11pt,a4paper]{article}
\pdfoutput=1

\usepackage[T1]{fontenc}
\usepackage[utf8]{inputenc}
\usepackage{amsmath,amsthm,mathtools}
\usepackage{newpxtext}
\usepackage[varbb]{newpxmath}
\usepackage[final,tracking=smallcaps]{microtype}
\usepackage[a4paper,inner=31mm,outer=31mm,top=30mm,bottom=32mm]{geometry}
\usepackage{booktabs,array}
\usepackage{enumitem}
\usepackage{xcolor}
\usepackage{titlesec}
\usepackage{tikz}
\usetikzlibrary{positioning,decorations.pathreplacing,calc}
\usepackage[font=small,labelfont={sc},labelsep=period,margin=8mm]{caption}
\usepackage{fancyhdr}
\usepackage[colorlinks=true,linkcolor=accent,citecolor=accent,urlcolor=accent]{hyperref}

\definecolor{accent}{HTML}{7A1F2B}
\definecolor{ink}{HTML}{1B1B1F}
\definecolor{soft}{HTML}{6B6B73}
\definecolor{blockA}{HTML}{2F5D8A}
\definecolor{blockB}{HTML}{3F7F5F}
\definecolor{blockC}{HTML}{B07A1E}
\color{ink}

\titleformat{\section}{\large\scshape\color{accent}}{\thesection.}{0.6em}{}
\titleformat{\subsection}{\normalsize\itshape}{\thesubsection.}{0.5em}{}
\titlespacing*{\section}{0pt}{2.2ex plus .6ex}{1.1ex}
\titlespacing*{\subsection}{0pt}{1.6ex plus .4ex}{0.7ex}

\setlist{itemsep=2pt,topsep=4pt,leftmargin=2.2em}

\newtheoremstyle{elegant}{9pt}{9pt}{\itshape}{}{\scshape\color{accent}}{.}{0.6em}{}
\newtheoremstyle{elegantrm}{9pt}{9pt}{}{}{\scshape\color{accent}}{.}{0.6em}{}
\theoremstyle{elegant}
\newtheorem{theorem}{Theorem}
\newtheorem{proposition}[theorem]{Proposition}
\newtheorem{lemma}[theorem]{Lemma}
\newtheorem{conjecture}[theorem]{Conjecture}
\theoremstyle{elegantrm}
\newtheorem{definition}[theorem]{Definition}
\newtheorem{example}[theorem]{Example}
\newtheorem{remark}[theorem]{Remark}
\newtheorem{question}[theorem]{Open question}

\newcommand{\R}{\mathbb{R}}

\newcommand{\Gz}{\mathcal{G}_0}
\newcommand{\Gaff}{\mathcal{G}_{\mathrm{aff}}}
\newcommand{\tphi}{\tilde\phi}
\newcommand{\tPhi}{\tilde\Phi}
\newcommand{\tz}{\tilde z}
\newcommand{\tu}{\tilde u}
\newcommand{\T}{\mathsf{T}}
\newcommand{\A}{\mathsf{A}}
\newcommand{\B}{\mathsf{B}}
\newcommand{\tA}{\tilde{\mathsf{A}}}
\newcommand{\tB}{\tilde{\mathsf{B}}}
\DeclareMathOperator{\diag}{diag}

\newcommand{\nz}{\not\equiv 0}

\begin{document}
\thispagestyle{empty}

\begin{center}
{\color{accent}\rule{0.38\textwidth}{0.6pt}}\\[14pt]
{\LARGE\scshape Global Identifiability of\\[2pt]
Shallow Kolmogorov--Arnold Networks}\\[14pt]
{\normalsize Marco Fronzi}\\[4pt]
{\small\itshape\color{soft} School of Physics, The University of Sydney\\
Sydney, Australia}\\[3pt]
{\small\color{soft}\href{mailto:marco.fronzi@sydney.edu.au}{\texttt{marco.fronzi@sydney.edu.au}}}\\[14pt]
{\color{accent}\rule{0.38\textwidth}{0.6pt}}
\end{center}

\vspace{6pt}
\begin{quote}\small
\textsc{Abstract.}
We prove a global identifiability theorem for scalar-output,
real-analytic Kolmogorov--Arnold networks with one hidden layer.
Suppose a representation with $m\ge 2$ hidden nodes and $n\ge 2m+2$
inputs satisfies a rank condition on three disjoint input blocks,
and no outer function is a polynomial of degree at most two.
Any analytic one-hidden-layer representation of the same function
on the same input box with at most $m$ hidden nodes then has
exactly $m$ nodes. The two representations agree up to hidden-node
permutations, affine changes of hidden coordinates, and compensating
additive constants. The outer functions are identified on the
attained hidden ranges.

Mixed third derivatives identify the hidden-node profiles through
a tensor decomposition; mixed second derivatives reconcile the
scalings across the input blocks. Examples with affine and
quadratic outer functions exhibit additional symmetries outside
the hypotheses. The main theorem is formalised in Lean~4.
\end{quote}
\vspace{2pt}

\section{Introduction}

A KAN with one hidden layer of $m$ nodes represents a function of $n$ variables
as
\begin{equation}\label{eq:kan}
  f(x)=\sum_{q=1}^{m}\Phi_q\Bigl(\sum_{p=1}^{n}\phi_{q,p}(x_p)\Bigr),
\end{equation}
where all $\phi_{q,p}$ and $\Phi_q$ are learnable functions of one variable.
If the learned functions are to be \emph{interpreted}, one must know to what
extent they are determined by $f$. Three kinds of freedom are always present:
the hidden nodes can be relabelled; each hidden coordinate
$z_q=\sum_p\phi_{q,p}(x_p)$ can be replaced by $\lambda_q z_q+\beta_q$ with a
compensating change of $\Phi_q$; and constants can be moved between the
summands. The question is whether anything else can happen.

KANs were introduced in \cite{LiuKAN}, with reference to the superposition
theorem of Kolmogorov \cite{Kolmogorov}; see also
\cite{Sprecher,BraunGriebel,SchmidtHieber} and, for superpositions more
generally, \cite{Buck,Khavinson,Vitushkin}.

Liu, Chatzi and Lai \cite[Prop.~3]{LiuChatziLai} prove
identifiability up to affine reparametrization for a single additive
hidden unit under continuity and strict monotonicity assumptions,
and leave the case of several units open. Bar-Shalom et al.\
\cite[Prop.~3.1]{BarShalom} establish permutation invariance of KANs
without proving its converse. Classical neural-network
identifiability results concern linear inner maps and fixed
activations
\cite{Sussmann,AlbertiniSontag,Fefferman,KurkovaKainen,VlacicBolcskei,StockGribonval}.
For such networks, tensors of derivatives or moments have also been used to
identify or train the weights \cite{Janzamin,Fornasier}.
Additive index models also use linear hidden indices: Yuan
\cite{Yuan} shows that they are identifiable when the indices are
linearly independent and at most one ridge function is quadratic;
see \cite[Prop.~3.1]{Pinkus} for the polynomial
ambiguities in sums of ridge functions. In contrast, each hidden
index here is a sum of unknown univariate functions of the inputs.

\paragraph{Contribution.}
Theorem~\ref{thm:main} gives sufficient conditions for global
identifiability of analytic KANs with several hidden nodes and
$n\ge 2m+2$ inputs. The tensor uniqueness step is classical
\cite{Kruskal,LeurgansRossAbel}; see also \cite{SidiropoulosBro,KoldaBader}.
The network-specific step uses mixed
second derivatives and the separate dependence on the input
coordinates to reduce the tensor scaling ambiguities to one
constant affine reparametrization per hidden node. The rank of the
derivative tensor also rules out representations with fewer nodes.
Section~\ref{sec:examples} gives counterexamples outside the
hypotheses; Section~\ref{sec:numerics} reports exact rank computations,
Section~\ref{sec:conj} states open problems, and
Section~\ref{sec:status} records what has and has not been checked.

\begin{figure}[t]
\centering
\begin{tikzpicture}[x=1cm,y=1cm,
  in/.style={circle,draw=#1,fill=#1!12,inner sep=0pt,minimum size=5.2mm,font=\scriptsize},
  hid/.style={circle,draw=accent,fill=accent!10,inner sep=0pt,minimum size=7mm,font=\footnotesize},
  outn/.style={circle,draw=ink,fill=ink!6,inner sep=0pt,minimum size=7mm,font=\footnotesize}]
  % inputs
  \foreach \i/\c in {1/blockA,2/blockA,3/blockA,4/blockB,5/blockB,6/blockB,7/blockC,8/blockC}{
    \node[in=\c] (x\i) at (\i*1.25,0) {$x_{\i}$};}
  % hidden
  \foreach \q in {1,2,3}{
    \node[hid] (z\q) at (\q*2.5+0.625,2.3) {$z_{\q}$};}
  \node[outn] (f) at (5.625,4.3) {$f$};
  \foreach \i in {1,...,8}{\foreach \q in {1,2,3}{\draw[soft!55,line width=0.25pt] (x\i) -- (z\q);}}
  \foreach \q in {1,2,3}{\draw[accent!80,line width=0.5pt] (z\q) -- (f);}
  \draw[decorate,decoration={brace,mirror,amplitude=4pt},blockA] (0.95,-0.45) -- (4.05,-0.45) node[midway,below=5pt,font=\small] {$A$};
  \draw[decorate,decoration={brace,mirror,amplitude=4pt},blockB] (4.70,-0.45) -- (7.80,-0.45) node[midway,below=5pt,font=\small] {$B$};
  \draw[decorate,decoration={brace,mirror,amplitude=4pt},blockC] (8.45,-0.45) -- (10.30,-0.45) node[midway,below=5pt,font=\small] {$C$};
  \node[font=\scriptsize,soft,anchor=west] at (9.0,1.15) {$\phi_{q,p}$};
  \node[font=\scriptsize,accent,anchor=west] at (7.25,3.45) {$\Phi_q$};
\end{tikzpicture}
\caption{A one-hidden-layer KAN with $m=3$ and $n=8=2m+2$. The proof uses three
disjoint blocks of inputs, $|A|=|B|=m$ and $|C|=2$. Third derivatives taken
with one index in each block form an $m\times m\times 2$ tensor whose rank-one
terms are the hidden nodes.}\label{fig:blocks}
\end{figure}
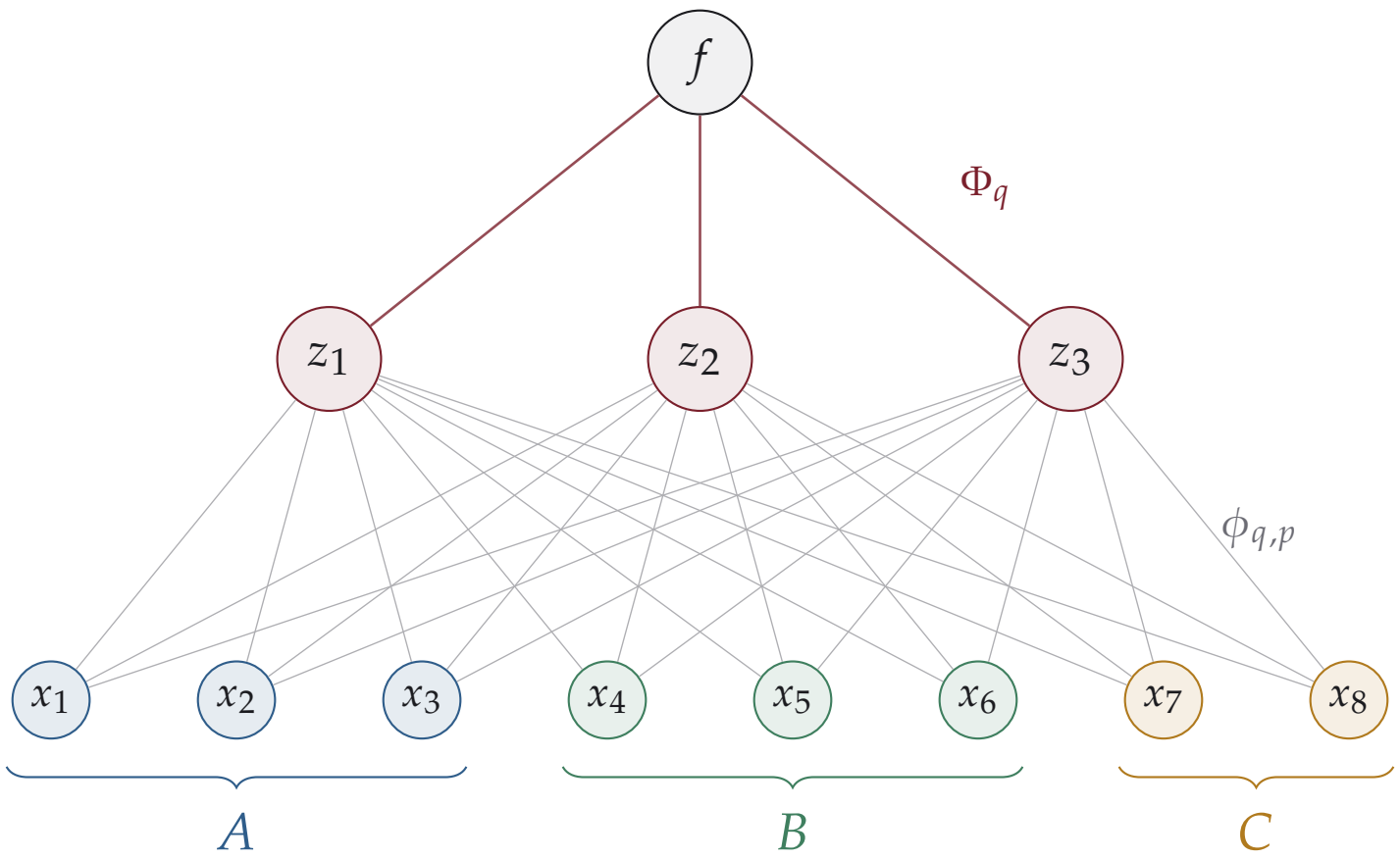

\section{Setting and the generic gauge group}\label{sec:setting}

Throughout, $\Omega=\prod_{p=1}^{n}I_p\subset\R^n$ is a box, each $I_p$ a
nonempty open interval. \emph{Analytic} means real-analytic, and $g\nz$ means
that $g$ does not vanish identically on its connected domain.

\begin{definition}\label{def:kan}
A \emph{KAN with $m$ hidden nodes on $\Omega$} is a tuple
$\Theta=(\phi_{q,p},\Phi_q)_{q\le m,\,p\le n}$ with $\phi_{q,p}\colon I_p\to\R$
and $\Phi_q\colon J_q\to\R$, where $J_q$ is an open interval containing
$z_q(\Omega)$ and $z_q(x)=\sum_p\phi_{q,p}(x_p)$. Its map is
$F_\Theta(x)=\sum_q\Phi_q(z_q(x))$. We write $u_{q,p}(x)=\phi_{q,p}'(x_p)$ and,
for $S\subset\{1,\dots,n\}$,
$U_S(x)=(u_{q,p}(x))_{q\le m,\,p\in S}\in\R^{m\times|S|}$, with rows
$u_q^S(x)$.
\end{definition}

\begin{definition}[Generic gauge group]\label{def:gauge}
$\Gz$ consists of the transformations $\Theta\mapsto\tilde\Theta$ given by a
permutation $\pi\in S_m$, scalars $\lambda_q\in\R\setminus\{0\}$,
$\beta_{q,p}\in\R$ and $d_q\in\R$ with $\sum_q d_q=0$:
\begin{equation}\label{eq:gauge}
  \tphi_{\pi(q),p}=\lambda_q\,\phi_{q,p}+\beta_{q,p},\qquad
  \tPhi_{\pi(q)}\bigl(\lambda_q s+\beta_q\bigr)=\Phi_q(s)+d_q,\qquad
  \beta_q=\textstyle\sum_p\beta_{q,p}.
\end{equation}
\end{definition}

Every element of $\Gz$ preserves the map: $\tz_{\pi(q)}=\lambda_q z_q+\beta_q$,
hence $F_{\tilde\Theta}=\sum_q(\Phi_q(z_q)+d_q)=F_\Theta$. As a group,
$\Gz\cong S_m\ltimes\bigl((\R^{\ast}\ltimes\R^{n})^{m}\times\R^{m-1}\bigr)$, of
dimension $m(n+1)+m-1$.

\begin{remark}[The discrete part is not $S_m$]\label{rem:signs}
Since $\lambda_q$ may be negative, the group of connected components of $\Gz$
is the hyperoctahedral group $\mathbb{Z}_2\wr S_m$. Normalising each hidden
coordinate to zero mean and unit variance removes $\beta_{q,p}$ and
$|\lambda_q|$ but leaves the signs; a sign convention is needed as well.
\end{remark}

\section{Main results}\label{sec:main}

The case $m=1$ is known in a closely related form \cite[Prop.~3]{LiuChatziLai}.
We include a short proof under $C^1$ hypotheses, as a baseline.

\begin{proposition}[One hidden node]\label{prop:m1}
Let $f=\Phi\bigl(\sum_p\phi_p(x_p)\bigr)$ on $\Omega$ with $\phi_p\in C^1(I_p)$,
$\Phi\in C^1(J)$, $\Phi'\neq0$ on $J$, and at least two non-constant $\phi_p$.
If $f=\tPhi\bigl(\sum_p\tphi_p(x_p)\bigr)$ on $\Omega$ with $C^1$ data, then
there are $a\neq0$ and $b_p\in\R$ with $\tphi_p=a\phi_p+b_p$ on $I_p$ and
$\tPhi(as+\sum_p b_p)=\Phi(s)$ on $z(\Omega)$.
\end{proposition}

\begin{theorem}[Uniqueness modulo $\Gz$]\label{thm:main}
Let $m\ge2$ and let $\Theta$ be an analytic KAN with $m$ hidden nodes on
$\Omega$ such that
\begin{enumerate}[label=\textup{(H\arabic*)}]
\item\label{H1} there are pairwise disjoint $A,B,C\subset\{1,\dots,n\}$ with
  $|A|=|B|=m$, $|C|=2$, such that $\det U_A\nz$, $\det U_B\nz$, and for all
  $q\neq q'$ the $2\times2$ minor of $U_C$ on rows $q,q'$ is $\nz$;
\item\label{H2} $\Phi_q'''\nz$ on $J_q$ for every $q$.
\end{enumerate}
Let $\tilde\Theta$ be any analytic KAN on $\Omega$ with $\tilde m\le m$ hidden
nodes and $F_{\tilde\Theta}=F_\Theta$ on $\Omega$. Then $\tilde m=m$ and
$\tilde\Theta\in\Gz\cdot\Theta$: there are $\pi$, $\lambda_q\neq0$,
$\beta_{q,p}$ and $d_q$ with $\sum_q d_q=0$ such that \eqref{eq:gauge} holds,
the first identity on $I_p$ and the second for $s\in z_q(\Omega)$.
\end{theorem}

Hypothesis \ref{H1} forces $n\ge 2m+2$. It says that the Jacobian of the hidden
layer has full rank on two disjoint blocks of $m$ inputs, and that no two
hidden nodes have proportional gradients on a third block of two inputs.
Hypothesis \ref{H2} says that no outer function is a polynomial of degree at
most two. Neither hypothesis involves monotonicity of the $\Phi_q$.

\begin{remark}[Canonical representative]\label{rem:canonical}
Fix a product probability measure $\mu$ with full support on
$\Omega$. Assume $\phi_{q,p}\in L^1(\mu_p)$ and
$z_q,\Phi_q\circ z_q\in L^2(\mu)$ for all relevant indices.
Under Theorem~\ref{thm:main}, center every incoming edge and normalize
each hidden coordinate to unit variance. Fix its sign by requiring a
positive value at the first point where it is nonzero in a fixed
enumeration of a countable dense subset of $\Omega$. Finally,
give all the functions $\Phi_q\circ z_q$ the same mean by
redistributing output constants.

The centered contributions
$g_q=\Phi_q\circ z_q-\int\Phi_q(z_q)\,d\mu$ are then determined
by $f$ up to order. They are pairwise distinct in $L^2(\mu)$:
by continuity and full support, equality in $L^2(\mu)$ would imply
pointwise equality, so the two contributions could be merged,
contradicting minimality. Order the $g_q$ by their values at the
first point of the fixed dense sequence where they differ.
This gives a unique representative on the attained hidden ranges.
The squared $L^2(\mu)$ norm is a useful first sorting key, but it
can have ties (Section~\ref{sec:conj}).
\end{remark}

\section{Proofs}\label{sec:proofs}

\begin{proof}[Proof of Proposition~\ref{prop:m1}]
Write $z=\sum_p\phi_p$ and $\tz=\sum_p\tphi_p$. For $p\ne r$,
$\partial_pf=\tPhi'(\tz)\tphi_p'$ gives
$\partial_pf\,\tphi_r'(x_r)=\partial_rf\,\tphi_p'(x_p)$. Inserting
$\partial_pf=\Phi'(z)\phi_p'$ and dividing by $\Phi'(z)\neq0$,
\begin{equation}\label{eq:m1}
  \phi_p'(x_p)\,\tphi_r'(x_r)=\phi_r'(x_r)\,\tphi_p'(x_p)\qquad(x\in\Omega).
\end{equation}
Let $\phi_r,\phi_{p_0}$ be non-constant, choose $x_r^0,x_{p_0}^0$ with
$\phi_r'(x_r^0)\neq0\neq\phi_{p_0}'(x_{p_0}^0)$, and set
$a=\tphi_r'(x_r^0)/\phi_r'(x_r^0)$. Since $\Omega$ is a box, \eqref{eq:m1} at
$x_r=x_r^0$ gives $\tphi_p'=a\phi_p'$ on $I_p$ for $p\neq r$, and then
\eqref{eq:m1} with $p=p_0$, $x_{p_0}=x_{p_0}^0$ gives $\tphi_r'=a\phi_r'$ on
$I_r$. So $\tphi_p=a\phi_p+b_p$. If $a=0$ then $f$ is constant, contradicting
$\partial_rf=\Phi'(z)\phi_r'\neq0$ at $x_r^0$. Hence $a\ne0$,
$\tz=az+\sum_pb_p$, and $\tPhi(az+\sum_pb_p)=\Phi(z)$.
\end{proof}

The algebraic core of Theorem~\ref{thm:main} is the full-rank case of
Kruskal's uniqueness theorem for three-way arrays \cite{Kruskal,Landsberg}. We
give the short direct proof by simultaneous diagonalisation, so that nothing
is imported.

\begin{lemma}\label{lem:J}
Let $m\ge2$ and $a_q,b_q\in\R^m$ $(q\le m)$ with $(a_q)$ and $(b_q)$ bases of $\R^m$, let
$c_q\in\R^2$ be pairwise linearly independent, and let
$\tilde a_q,\tilde b_q\in\R^m$, $\tilde c_q\in\R^2$ be arbitrary with
\[
  \sum_{q=1}^{m}a_q\otimes b_q\otimes c_q
  =\sum_{q=1}^{m}\tilde a_q\otimes\tilde b_q\otimes\tilde c_q .
\]
Then $(\tilde a_q)$ and $(\tilde b_q)$ are bases of $\R^m$, and there are a
unique $\pi\in S_m$ and scalars with $\alpha_q\beta_q\gamma_q=1$ such that
$\tilde a_{\pi(q)}=\alpha_qa_q$, $\tilde b_{\pi(q)}=\beta_qb_q$ and
$\tilde c_{\pi(q)}=\gamma_qc_q$.
\end{lemma}

\begin{proof}
Let $\A=[a_1|\cdots|a_m]$ and define $\B,\tA,\tB$ likewise. Contracting the
third slot with $w\in\R^2$ gives
$M_w=\A D_w\B^{\T}=\tA\tilde D_w\tB^{\T}$ with $D_w=\diag(c_q\cdot w)$,
$\tilde D_w=\diag(\tilde c_q\cdot w)$. Each $c_q\neq0$, since $m\ge2$ and the
$c_q$ are pairwise independent. Choose linearly
independent $w,w'$ outside the lines $c_q^{\perp}$ and put
$\rho_q=(c_q\cdot w)/(c_q\cdot w')$. The $\rho_q$ are nonzero and pairwise
distinct, because
$(c_q\cdot w)(c_{q'}\cdot w')-(c_{q'}\cdot w)(c_q\cdot w')
=\det[c_q\,c_{q'}]\det[w\,w']\neq0$ for $q\neq q'$. Then $M_w$ and $M_{w'}$ are
invertible, hence so are $\tA,\tB,\tilde D_w,\tilde D_{w'}$, and
\[
  M_wM_{w'}^{-1}=\A\,\diag(\rho_q)\,\A^{-1}=\tA\,\diag(\tilde\rho_q)\,\tA^{-1}.
\]
The spectrum is simple, so eigenlines are unique: there is a unique $\pi$ with
$\tilde\rho_{\pi(q)}=\rho_q$ and $\tilde a_{\pi(q)}=\alpha_qa_q$,
$\alpha_q\neq0$. Taking transposes,
$(M_{w'}^{-1}M_w)^{\T}=\B\,\diag(\rho_q)\,\B^{-1}=\tB\,\diag(\tilde\rho_q)\,\tB^{-1}$,
so $\tilde b_{\pi'(q)}=\beta_qb_q$ with $\tilde\rho_{\pi'(q)}=\rho_q$ and
$\beta_q\ne0$; the $\rho_q$ being distinct, $\pi'=\pi$. Substituting,
$\sum_qa_q\otimes b_q\otimes(c_q-\alpha_q\beta_q\tilde c_{\pi(q)})=0$, and the
$a_q\otimes b_q$ are linearly independent, so
$\tilde c_{\pi(q)}=(\alpha_q\beta_q)^{-1}c_q$.
\end{proof}

\begin{proof}[Proof of Theorem~\ref{thm:main}]
If $\tilde m<m$, pad $\tilde\Theta$ with nodes $\tphi_{q,p}=0$, $\tPhi_q=0$ on
$\tilde J_q=\R$; both networks then have $m$ nodes. Write $f=F_\Theta$.

\smallskip\noindent\textit{Step 0: a generic box.}
The functions $\det U_A$, $\det U_B$, the $2\times2$ minors of $U_C$,
$\Phi_q''\circ z_q$ and $\Phi_q'''\circ z_q$ are analytic on the connected set
$\Omega$. The first three families are $\nz$ by \ref{H1}. By \ref{H1} each row
of $U_A$ is $\nz$, so $z_q$ is non-constant and $z_q(\Omega)$ is a
non-degenerate interval; as $\Phi_q'''\nz$ has isolated zeros,
$\Phi_q'''\circ z_q\nz$, and likewise $\Phi_q''\circ z_q\nz$. Fix $x^0$ where
none of these functions vanishes and an open box $W\ni x^0$ in $\Omega$ on
which none vanishes.

\smallskip\noindent\textit{Step 1: the third-order tensor.}
For $a\in A$, $b\in B$, $c\in C$ the indices are distinct, so on $W$
\begin{equation}\label{eq:third}
  \partial_a\partial_b\partial_cf
  =\sum_q\Phi_q'''(z_q)\,u_{q,a}u_{q,b}u_{q,c}
  =\sum_q\tPhi_q'''(\tz_q)\,\tu_{q,a}\tu_{q,b}\tu_{q,c}.
\end{equation}
At each $x\in W$ apply Lemma~\ref{lem:J} with $a_q=u_q^A$, $b_q=u_q^B$,
$c_q=\Phi_q'''(z_q)u_q^C$ and the corresponding quantities with tildes. By the
lemma $\tilde U_A(x)$ is invertible; a padded node would give a zero row, so
$\tilde m=m$. The lemma gives $\pi_x\in S_m$ and nonzero scalars
$\alpha_q(x),\beta_q(x)$ with $\tu^A_{\pi_x(q)}=\alpha_qu^A_q$,
$\tu^B_{\pi_x(q)}=\beta_qu^B_q$, and
$\tPhi'''_{\pi_x(q)}(\tz_{\pi_x(q)})\,\tu^C_{\pi_x(q)}
=\gamma_q\Phi_q'''(z_q)\,u_q^C\neq0$. The right-hand side is nonzero, hence
$\tPhi'''_{\pi_x(q)}(\tz_{\pi_x(q)})\neq0$ and, with
$\kappa_q(x)=\gamma_q\Phi_q'''(z_q)/\tPhi'''_{\pi_x(q)}(\tz_{\pi_x(q)})\neq0$,
\begin{equation}\label{eq:scal}
  \tu^A_{\pi_x(q)}=\alpha_q\,u^A_q,\qquad
  \tu^B_{\pi_x(q)}=\beta_q\,u^B_q,\qquad
  \tu^C_{\pi_x(q)}=\kappa_q\,u^C_q .
\end{equation}
The permutation is locally constant: the lines $\R u_q^A(x)$ and
$\R\tu_q^A(x)$ depend continuously on $x$, so if $x_k\to x$ with
$\pi_{x_k}=\sigma$ then $\R\tu^A_{\sigma(q)}(x)=\R u^A_q(x)=\R\tu^A_{\pi_x(q)}(x)$,
and $\sigma=\pi_x$ because the $\tu^A_q(x)$ form a basis. As $W$ is connected,
$\pi_x=\pi$ on $W$. Relabel $\tilde\Theta$ so that $\pi=\mathrm{id}$.

\smallskip\noindent\textit{Step 2: the Hessian ties the blocks.}
For $a\in A$, $b\in B$ and $x\in W$, by \eqref{eq:scal},
\[
  \sum_q\Phi_q''(z_q)\,u_{q,a}u_{q,b}=\partial_a\partial_bf
  =\sum_q\tPhi_q''(\tz_q)\,\alpha_q\beta_q\,u_{q,a}u_{q,b}.
\]
The family $\{u_q^A\otimes u_q^B\}_q$ is linearly independent, so
$\Phi_q''(z_q)=\alpha_q\beta_q\tPhi_q''(\tz_q)$. The families
$\{u_q^A\otimes u_q^C\}_q$ and $\{u_q^B\otimes u_q^C\}_q$ are independent as
well, since $U_A,U_B$ are invertible and $u_q^C\neq0$; they give the same
identity with $\alpha_q\kappa_q$ and $\beta_q\kappa_q$. Because
$\Phi_q''(z_q)\neq0$ on $W$, we get $\alpha_q=\beta_q=\kappa_q$ and
\begin{equation}\label{eq:hess}
  \Phi_q''(z_q)=\alpha_q^2\,\tPhi_q''(\tz_q)\neq0\qquad\text{on }W.
\end{equation}

\smallskip\noindent\textit{Step 3: the scale is constant.}
Since $u_q^A(x^0)\neq0\neq u_q^B(x^0)$ there are $a\in A$, $b\in B$ with
$u_{q,a}(x^0)\neq0\neq u_{q,b}(x^0)$; shrink the box $W$ so that these do not
vanish on it. By \eqref{eq:scal},
$\alpha_q(x)=\tphi_{q,a}'(x_a)/\phi_{q,a}'(x_a)=\tphi_{q,b}'(x_b)/\phi_{q,b}'(x_b)$
on $W$. A function of $x_a$ alone that equals a function of $x_b$ alone is
constant, so $\alpha_q\equiv\lambda_q\neq0$, and
$\tphi_{q,p}'=\lambda_q\phi_{q,p}'$ on $W_p$ for all $p\in A\cup B\cup C$.

\smallskip\noindent\textit{Step 4: the remaining inputs.}
For $p\notin A\cup B\cup C$, $a\in A$ and $x\in W$,
$\sum_q\Phi_q''(z_q)\phi_{q,p}'u_{q,a}=\partial_p\partial_af
=\sum_q\tPhi_q''(\tz_q)\tphi_{q,p}'\lambda_qu_{q,a}$. The rows of $U_A$ are
independent, so
$\Phi_q''(z_q)\phi_{q,p}'=\lambda_q\tPhi_q''(\tz_q)\tphi_{q,p}'$, and
\eqref{eq:hess} gives $\tphi_{q,p}'=\lambda_q\phi_{q,p}'$ on $W_p$.

\smallskip\noindent\textit{Step 5: from the box to $\Omega$.}
$\tphi_{q,p}'-\lambda_q\phi_{q,p}'$ is analytic on $I_p$ and vanishes on the
open subinterval $W_p$, hence on $I_p$. Thus
$\tphi_{q,p}=\lambda_q\phi_{q,p}+\beta_{q,p}$ and $\tz_q=\lambda_qz_q+\beta_q$.

\smallskip\noindent\textit{Step 6: the outer functions.}
$\Psi_q(s)=\tPhi_q(\lambda_qs+\beta_q)-\Phi_q(s)$ is analytic on an open
interval $J_q'\supseteq z_q(\Omega)$ and $\sum_q\Psi_q(z_q)=0$ on $\Omega$.
Applying $\partial_a$ for $a\in A$ gives $\sum_q\Psi_q'(z_q)u_{q,a}=0$, and
since $U_A$ is invertible on $W$, $\Psi_q'(z_q(x))=0$ on $W$. As
$u_q^A\neq0$ on $W$, $z_q$ is non-constant there and $z_q(W)$ contains an open
interval; hence $\Psi_q'\equiv0$ on $J_q'$, $\Psi_q\equiv d_q$, and
$\sum_qd_q=0$.
\end{proof}

\section{What each hypothesis excludes}\label{sec:examples}

The following networks have the same map as a given $\Theta$ but lie outside
$\Gz\cdot\Theta$. Membership in the orbit would imply
$\tz_{\pi(q)}=\lambda_qz_q+\beta_q$ for some $\pi$; this is the test used.

\begin{example}[Shear; an affine outer function]\label{ex:shear}
Let $m=2$, $\Phi_2=\mathrm{id}$, $f=\Phi_1(z_1)+z_2$, with some $\phi_{1,p}$
non-constant and $\Phi_1$ not affine. For $c\neq0$ put
$\tPhi_1(s)=\Phi_1(s)+cs$, $\tphi_{1,p}=\phi_{1,p}$,
$\tphi_{2,p}=\phi_{2,p}-c\,\phi_{1,p}$, $\tPhi_2=\mathrm{id}$. Then
$F_{\tilde\Theta}=f$. If $\pi=\mathrm{id}$, then $\lambda_1=1$,
$\beta_{1,p}=0$ and $cs=d_1$ on an interval, so $c=0$; if $\pi$ is the
transposition, $\Phi_1$ is affine. Hypothesis \ref{H2} fails for $\Phi_2$.
\end{example}

\begin{example}[Rotation; quadratic outer functions]\label{ex:rot}
Let $m=2$, $\Phi_1=\Phi_2=s^2$, $f=z_1^2+z_2^2$, with $1,z_1,z_2$ linearly
independent. For $\theta\notin\frac{\pi}{2}\mathbb{Z}$ let
$\tz=R_\theta z$, that is
$\tphi_{1,p}=\cos\theta\,\phi_{1,p}+\sin\theta\,\phi_{2,p}$ and
$\tphi_{2,p}=-\sin\theta\,\phi_{1,p}+\cos\theta\,\phi_{2,p}$, with
$\tPhi_q=s^2$. Then $F_{\tilde\Theta}=f$, and $\tz_1$ is not of the form
$\lambda z_q+\beta$. Here the permutation of the two nodes, composed with a
sign change, is $R_{\pi/2}$ and lies in a connected family of symmetries: the
discrete and continuous freedoms are no longer separate.
\end{example}

\begin{example}[Two inputs; exponential outer functions]\label{ex:exp}
Let $\Omega=(0,1)^2$, $m=2$, $\Phi_1=\Phi_2=\exp$ and
$f=e^{x_1+x_2}+e^{2x_1-x_2}$. For $0<\varepsilon<1$ put
$\tphi_{1,1}=x_1$, $\tphi_{1,2}=\log(e^{x_2}-\varepsilon e^{-x_2})$,
$\tphi_{2,1}=\log(\varepsilon e^{x_1}+e^{2x_1})$, $\tphi_{2,2}=-x_2$,
$\tPhi_q=\exp$. Then
$F_{\tilde\Theta}=e^{x_1}(e^{x_2}-\varepsilon e^{-x_2})
+(\varepsilon e^{x_1}+e^{2x_1})e^{-x_2}=f$, while $\tphi_{2,1}$ is not affine
and both $\phi_{q,1}$ are. This is the non-uniqueness of matrix rank
factorisations $\sum_qg_q(x_1)h_q(x_2)$; it uses $n=2$, where \ref{H1} cannot
hold.
\end{example}

\begin{example}[Smooth but not analytic, $m=1$]\label{ex:flat}
Let $\Omega=(0,2)^2$, $\phi_p(t)=t$, $\Phi(s)=0$ for $s\le3$ and
$\Phi(s)=e^{-1/(s-3)}$ for $s>3$. For $\eta\in C_c^\infty((0,\frac12))$,
$\eta\nz$, $|\eta|\le\frac12$, the network $\tphi_1=t+\eta$, $\tphi_2=t$,
$\tPhi=\Phi$ has the same map: where $\eta\neq0$ both arguments are below $3$.
This shows that in Proposition~\ref{prop:m1} the condition $\Phi'\neq0$ cannot
be dropped for $C^\infty$ data. It is not a counterexample to
Theorem~\ref{thm:main} for smooth data, since $m=1$.
\end{example}

\begin{question}\label{q:smooth}
Does Theorem~\ref{thm:main} hold for $C^\infty$ (or $C^3$) data under
\ref{H1}--\ref{H2}? Steps~1--4 work on every box where the functions of Step~0
do not vanish; whether the resulting $(\pi,\lambda)$ agree on different boxes
is not known to us.
\end{question}

\section{Exact computations for few inputs}\label{sec:numerics}

To probe the regime $n<2m+2$ we consider the family in which every
$\phi_{q,p}$ is a polynomial of degree at most $d$ and every $\Phi_q$ a
polynomial of degree at most $D$. It has $N=mn(d+1)+m(D+1)$ parameters and is
preserved by $\Gz$, whose orbits have expected dimension $g=m(n+1)+m-1$. We
computed the rank of the differential of $\Theta\mapsto F_\Theta$ at random
parameters, exactly over $\mathbb{F}_p$ with $p=2^{31}-1$, for three seeds per
case. Since the rank at a sample bounds the generic rank from below, a rank
equal to $N-g$ proves that the generic kernel has dimension at most $g$.

\begin{table}[h]
\centering\small
\begin{tabular}{@{}llcc@{}}
\toprule
 & $(n,m)$ & $(d,D)$ & kernel beyond $g$\\
\midrule
Theorem~\ref{thm:main} applies & $(6,2)$ & $(3,3),(2,4)$ & $0$\\
Proposition~\ref{prop:m1} applies & $(3,1)$ & $(3,3)$ & $0$\\
Quadratic outer functions & $(6,2)$ & $(3,2)$ & $1$\\
Affine outer functions & $(6,2)$ & $(3,1)$ & $18$\\
\midrule
Few inputs & $(3,2)$ & $(3,3),(2,3),(3,4),(4,4)$ & $0$\\
 & $(4,2),(5,2),(3,3),(4,3)$ & $(3,3)$ & $0$\\
 & $(3,4)$ & $(3,3),(4,4)$ & $0$\\
Two inputs & $(2,2),(2,3)$ & $(3,3),(4,4)$ & $0$\\
 & $(2,4)$ & $(4,4)$ & $0$\\
\bottomrule
\end{tabular}
\caption{Dimension of the kernel of the differential beyond the gauge
dimension $g$. All cases that were run are listed; the three seeds agree in
every case. The first block is a set of benchmarks with known answers,
computed in the same run.}\label{tab:rank}
\end{table}

The benchmarks behave as the theory predicts: no extra kernel where the
theorems apply, and one extra direction, the rotation of
Example~\ref{ex:rot}, for two quadratic outer functions. For $n\in\{2,\dots,5\}$
and $m\le4$ no extra kernel appears when $D\ge3$.

\paragraph{Limits.} These are infinitesimal statements at generic points;
they do not give global uniqueness. The competitor is confined to the same
polynomial family. That the gauge orbit has dimension exactly $g$ at a generic
point was assumed, not proved. No family containing the exponential was
tested, so Example~\ref{ex:exp} is not seen by these computations; the value
$18$ for affine outer functions is reported but not explained.

\section{Conjectures}\label{sec:conj}

\begin{conjecture}[Few inputs]\label{conj:small}
For generic analytic $\Theta$ with $m\ge2$ hidden nodes and $n\ge3$ inputs, the
conclusion of Theorem~\ref{thm:main} holds. The exceptional set is described
by conditions on the outer functions and by the existence of additive
relations $\sum_q\psi_q(z_q)\equiv0$ with non-constant $\psi_q$, not by a lower
bound on $n$.
\end{conjecture}

Such additive relations are the abelian relations of the web formed by the
level sets of the hidden coordinates; for planar webs their number is bounded
by a classical theorem attributed to Bol \cite{GoldbergLychagin}.

For a deep KAN with widths $(n_0,\dots,n_L)$, node values
$z_{l+1,j}=\sum_i\phi_{l,j,i}(z_{l,i})$ and $z_0=x$, the generic gauge group is
$\Gz=\prod_{l=1}^{L-1}S_{n_l}\ltimes\Gaff$, where $\Gaff$ acts by
$\tphi_{l,j,i}(s)=\lambda_{l+1,j}\,\phi_{l,j,i}\bigl((s-\beta_{l,i})/\lambda_{l,i}\bigr)+\beta_{l,j,i}$
with $\sum_i\beta_{l,j,i}=\beta_{l+1,j}$, and $\lambda=1$, $\beta=0$ on input
and output nodes.

\begin{conjecture}[Deep networks]\label{conj:deep}
Let $\Theta$ be an analytic KAN of widths $(n_0,\dots,n_L)$ on a box such that:
the widths are irreducible; every hidden node has two functionally independent
incoming channels; for each hidden layer $l$, the only solutions of
$\sum_i\psi_i(z_{l,i})\equiv0$ are constants; for each hidden node the
third derivatives of its outgoing functions do not all vanish identically; and
the widths satisfy a suitable bound, of which
$n_l\ge 2n_{l+1}+2$ for $0\le l\le L-2$ is the form suggested by
Theorem~\ref{thm:main}. Then every analytic KAN of the same widths with the
same map lies in $\Gz\cdot\Theta$.
\end{conjecture}

The method of Theorem~\ref{thm:main} does not extend. Seen from the input
side, the third derivatives of a deep network have a Tucker form with a
non-diagonal core; seen from the output side, the last hidden layer is not
additive in $x$ and the mixed derivatives acquire terms in
$\phi''\,\partial^2z\,\partial z$. No evidence for or against
Conjecture~\ref{conj:deep} is offered here.

\paragraph{Symmetric targets.} Suppose $f\circ\tau=f$ for all $\tau$ in a
group $H$ of permutations of the inputs, with $\Omega$ and $\mu$ invariant.
Whenever uniqueness modulo $\Gz$ holds, $\tau\cdot\Theta\in\Gz\cdot\Theta$, and
minimality makes the permutation part unique. This defines a homomorphism
$H\to\mathbb{Z}_2\wr S_m$ whose conjugacy class depends only on $f$: the hidden
nodes form a signed $H$-set. Any gauge-invariant and $H$-invariant importance
functional is constant on its orbits, so a strictly separating functional
cannot exist when this action is non-trivial, and every canonical ordering
must break the symmetry of $f$.

\section{Status of the claims}\label{sec:status}

\begin{itemize}
\item Theorem~\ref{thm:main}, Proposition~\ref{prop:m1}, and
  Lemma~\ref{lem:J} are proved in Section~\ref{sec:proofs}.
  The equal-width case of Theorem~\ref{thm:main}, the exclusion of
  narrower representations, and Lemma~\ref{lem:J} were formalised
  in Lean~4 (v4.37.0-rc1) with Mathlib (tag v4.37.0-rc1), as the
  theorems \texttt{kan\_unique\_mod\_gauge},
  \texttt{kan\_width\_minimal} and \texttt{lemmaJ} of the namespace
  \texttt{KanIdentifiability}; the sources are attached as ancillary
  files. The formalised results compile without
  \texttt{sorry}, and the axiom check reports only
  \texttt{propext}, \texttt{Classical.choice}, and
  \texttt{Quot.sound}. The author compared the formal statements
  with the corresponding statements in the manuscript. Only the
  separation-of-variables step of Proposition~\ref{prop:m1}
  was formalised.
\item Novelty of Theorem~\ref{thm:main}: no prior result was located in the
  sources searched (3~December 2026: arXiv, Crossref and general web search).
\end{itemize}


\begin{thebibliography}{99}\small
\bibitem{AlbertiniSontag} F.~Albertini and E.~D.~Sontag, For neural networks,
  function determines form, \emph{Neural Networks} \textbf{6} (1993), 975--990.
\bibitem{BarShalom} G.~Bar-Shalom, A.~Tavory, I.~Evron, M.~Bechler-Speicher,
  I.~Guy and H.~Maron, A graph meta-network for learning on
  Kolmogorov--Arnold networks, arXiv:2602.16316 (2026).
\bibitem{BraunGriebel} J.~Braun and M.~Griebel, On a constructive proof of Kolmogorov's superposition theorem, \emph{Constr.\ Approx.} \textbf{30} (2009), 653--675.
\bibitem{Buck} R.~C.~Buck, Approximate complexity and functional representation, \emph{J.\ Math.\ Anal.\ Appl.} \textbf{70} (1979), 280--298.
\bibitem{Fefferman} C.~Fefferman, Reconstructing a neural net from its output,
  \emph{Rev.\ Mat.\ Iberoam.} \textbf{10} (1994), 507--555.
\bibitem{Fornasier} M.~Fornasier, J.~Vyb\'{\i}ral and I.~Daubechies, Robust and resource efficient identification of shallow neural networks by fewest samples, arXiv:1804.01592 (2018).
\bibitem{GoldbergLychagin} V.~V.~Goldberg and V.~V.~Lychagin, Abelian
  equations and rank problems for planar webs, arXiv:math/0605124 (2006).
\bibitem{Janzamin} M.~Janzamin, H.~Sedghi and A.~Anandkumar, Beating the perils of non-convexity: guaranteed training of neural networks using tensor methods, arXiv:1506.08473 (2015).
\bibitem{Khavinson} S.~Ya.~Khavinson, \emph{Best Approximation by Linear Superpositions (Approximate Nomography)}, Transl.\ Math.\ Monogr.\ 159, American Mathematical Society, 1996. doi:10.1090/mmono/159.
\bibitem{KoldaBader} T.~G.~Kolda and B.~W.~Bader, Tensor decompositions and applications, \emph{SIAM Rev.} \textbf{51} (2009), 455--500.
\bibitem{Kolmogorov} A.~N.~Kolmogorov, On the representation of continuous functions of many variables by superposition of continuous functions of one variable and addition, \emph{Amer.\ Math.\ Soc.\ Transl.\ (2)} \textbf{28} (1963), 55--59 (English translation).
\bibitem{Kruskal} J.~B.~Kruskal, Three-way arrays: rank and uniqueness of
  trilinear decompositions, with application to arithmetic complexity and
  statistics, \emph{Linear Algebra Appl.} \textbf{18} (1977), 95--138.
\bibitem{KurkovaKainen} V.~K\r{u}rkov\'a and P.~C.~Kainen, Functionally equivalent feedforward neural networks, \emph{Neural Comput.} \textbf{6} (1994), 543--558.
\bibitem{Landsberg} J.~M.~Landsberg, Kruskal's theorem, arXiv:0902.0543 (2009).
\bibitem{LeurgansRossAbel} S.~E.~Leurgans, R.~T.~Ross and R.~B.~Abel, A
  decomposition for three-way arrays, \emph{SIAM J.\ Matrix Anal.\ Appl.}
  \textbf{14} (1993), 1064--1083.
\bibitem{LiuChatziLai} W.~Liu, E.~Chatzi and Z.~Lai, On the rate of
  convergence of Kolmogorov--Arnold network regression estimators,
  arXiv:2509.19830 (2025).
\bibitem{LiuKAN} Z.~Liu, Y.~Wang, S.~Vaidya, F.~Ruehle, J.~Halverson, M.~Solja\v{c}i\'c, T.~Y.~Hou and M.~Tegmark, KAN: Kolmogorov--Arnold networks, arXiv:2404.19756 (2024).
\bibitem{Pinkus} A.~Pinkus, Smoothness and uniqueness in ridge function
  representation, \emph{Indag.\ Math.} \textbf{24} (2013), 725--738.
\bibitem{SchmidtHieber} J.~Schmidt-Hieber, The Kolmogorov--Arnold representation theorem revisited, \emph{Neural Networks} \textbf{137} (2021), 119--126.
\bibitem{SidiropoulosBro} N.~D.~Sidiropoulos and R.~Bro, On the uniqueness of multilinear decomposition of $N$-way arrays, \emph{J.\ Chemometrics} \textbf{14} (2000), 229--239.
\bibitem{Sprecher} D.~A.~Sprecher, On the structure of continuous functions of several variables, \emph{Trans.\ Amer.\ Math.\ Soc.} \textbf{115} (1965), 340--355.
\bibitem{StockGribonval} P.~Stock and R.~Gribonval, An embedding of ReLU networks and an analysis of their identifiability, \emph{Constr.\ Approx.} \textbf{57} (2023), 853--899.
\bibitem{Sussmann} H.~J.~Sussmann, Uniqueness of the weights for minimal
  feedforward nets with a given input-output map, \emph{Neural Networks}
  \textbf{5} (1992), 589--593.
\bibitem{Vitushkin} A.~G.~Vitushkin, On Hilbert's thirteenth problem and related questions, \emph{Russian Math.\ Surveys} \textbf{59} (2004), 11--25.
\bibitem{VlacicBolcskei} V.~Vla\v{c}i\'c and H.~B\"olcskei, Affine symmetries and neural network identifiability, \emph{Adv.\ Math.} \textbf{376} (2021), 107485.
\bibitem{Yuan} M.~Yuan, On the identifiability of additive index models,
  \emph{Statist.\ Sinica} \textbf{21} (2011), 1901--1911.
\end{thebibliography}
\end{document}